\documentclass[conference]{IEEEtran}

\usepackage[utf8]{inputenc}
\usepackage[T1]{fontenc}
\usepackage{times}
\usepackage[numbers]{natbib}
\usepackage{amsmath,amssymb}
\usepackage{graphicx}
\usepackage{capt-of}
\usepackage{booktabs}
\usepackage{array}
\usepackage{dblfloatfix}
\usepackage{balance}
\usepackage{url}
\usepackage{xcolor}
\usepackage[bookmarks=true]{hyperref}
\hypersetup{hidelinks}
\newcommand{\rssincludegraphics}[2][\textwidth]{%
 \IfFileExists{#2}{%
 \includegraphics[width=#1]{#2}%
 }{%
 \fbox{\parbox{0.96\textwidth}{\centering\small
 Figure placeholder\\[2pt]\texttt{\detokenize{#2}}\\[2pt]
 Upload the original image to replace this box.}}%
 }%
}

\title{TachinPose-VET: Egocentric 3D Hand Tracking with Vision, Electromagnetic, and Tactile Sensing}
\author{
 \IEEEauthorblockN{Baojun Guo, Yingtian Xu, Yi Liu,\\
 Liangsong Lu, Qing Zhu, Ziqi Zhang, Siyuan Wang, Yuan Yin, Jiancheng Lai}
 \IEEEauthorblockA{\textit{TachinTech}\\[.4ex]
  \href{https://tachintech.github.io/TachinPose-VET/}{\textcolor[HTML]{075C87}{\textbf{TachinPose-VET Website}}}
  \enspace\textbar\enspace
  \href{https://huggingface.co/datasets/Tachin-TachinTech/TachinGlove_Pro-E}{\textcolor[HTML]{075C87}{\textbf{Ego-TachinPose\_Pro-E Multimodal Dataset}}}
  \enspace\textit{(poses inferred by TachinPose-VET)}}
}

\hypersetup{
 pdfauthor={Baojun Guo, Yingtian Xu, Yi Liu, Liangsong Lu, Qing Zhu, Ziqi Zhang, Siyuan Wang, Yuan Yin, Jiancheng Lai},
 pdftitle={TachinPose-VET},
 pdfsubject={Egocentric 3D Hand Tracking with Vision, Electromagnetic, and Tactile Sensing},
 pdfkeywords={Robotics; Hand Tracking; Electromagnetic Sensing; Tactile Sensing}
}

\begin{document}

\makeatletter
\g@addto@macro\@maketitle{%
  \begin{minipage}{\textwidth}
    \centering
    \rssincludegraphics{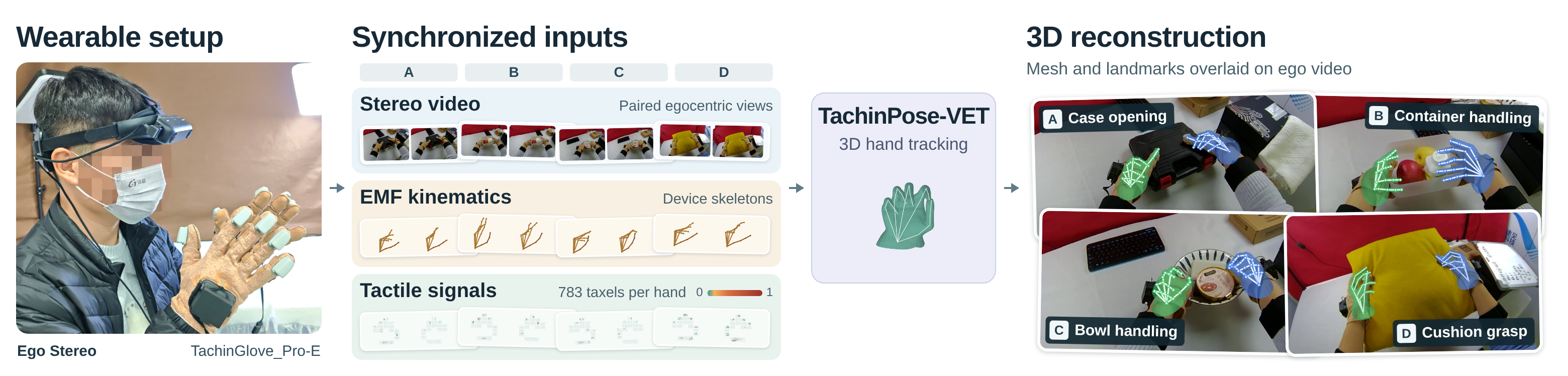}
    \setcounter{figure}{0}
    \captionof{figure}{Overview of TachinPose-VET. A head-mounted stereo camera and TachinGlove\_Pro-E gloves capture synchronized egocentric video, electromagnetic sensing (EMF) observations, and full-hand tactile signals. Examples A--D pair stereo views, glove-derived EMF skeletons, and normalized tactile responses with reconstructed hand meshes and landmarks. Green and blue indicate the left and right hands, respectively.}
    \label{fig:overview}
  \end{minipage}\par
  \vspace{.5em}
}
\makeatother
\maketitle

\begin{abstract}
Egocentric (EGO) data play a critical role in training robot foundation models. High-quality egocentric data for embodied foundation models can be substantially more useful when paired with accurate hand pose and contact information; such information is currently acquired primarily using sensing gloves. However, sensing gloves alter the visual appearance of the hand, degrading the performance of hand trackers designed for bare hands and thereby reducing hand-tracking accuracy.
We present TachinPose-VET, an egocentric 3D hand tracking framework that fuses stereo vision with wrist-local electromagnetic sensing (EMF) and full-hand tactile signals from TachinGlove\_Pro-E gloves under optical motion capture (MoCap) supervision.
We evaluate four modality configurations on a dataset of 161 synchronized MoCap-supervised sessions using a session-disjoint split.
Compared with the EgoHand-based stereo visual baseline, the full model reduces Procrustes-aligned mean per-joint position error (PA-MPJPE) by 27.47\%, wrist-relative MPJPE (Rel-MPJPE) by 14.04\%, and camera-space absolute MPJPE (Abs-MPJPE) by 4.63\%.
EMF observations account for most of the articulation improvement, while tactile signals provide additional gains when fused with EMF.
\end{abstract}

\IEEEpeerreviewmaketitle

\section{Introduction}

\begin{figure*}[!t]
 \centering
 \rssincludegraphics[.82\textwidth]{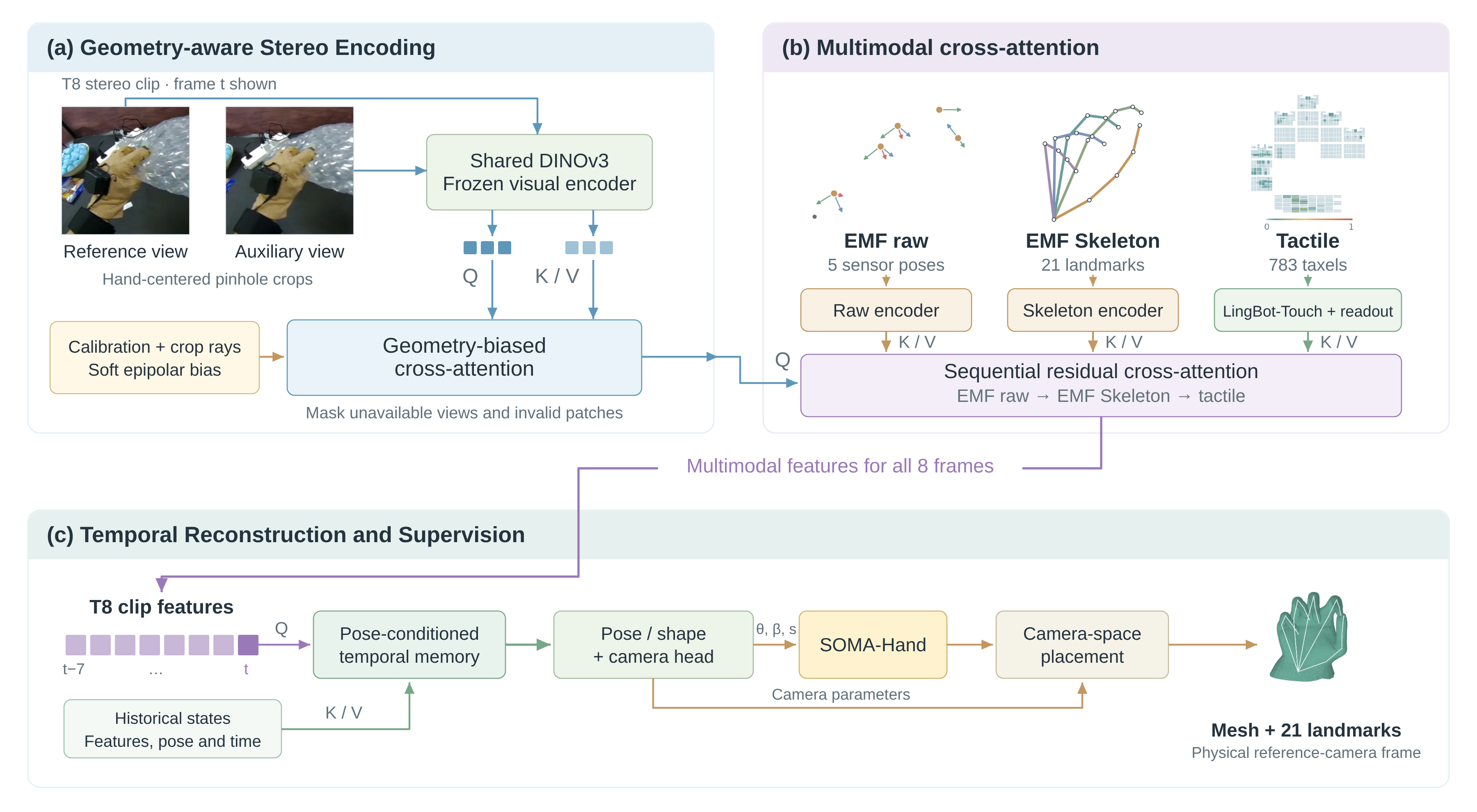}
 \caption{TachinPose-VET augments stereo hand tracking with glove sensor observations.  (a) Geometry-aware attention fuses features from the calibrated stereo pair. (b) EMF raw, EMF Skeleton, and tactile tokens sequentially condition visual queries through residual cross-attention. (c) Pose-conditioned memory combines current and historical features. The decoder reconstructs a SOMA-Hand mesh and 21 landmarks in the reference-camera frame. }
 \label{fig:architecture}
\end{figure*}

Recent embodied foundation models increasingly rely on large-scale human demonstrations to learn generalizable robotic skills. Egocentric (EGO) videos provide a scalable source of dexterous manipulation data. EgoScale shows that scaling action-labeled EGO videos beyond 20,000 hours improves VLA pretraining and downstream manipulation, with a log-linear relationship between data scale and validation loss~\citep{zheng2026egoscalescalingdexterousmanipulation}. Similarly, NVIDIA GR00T 2 combines over 400,000 hours of EGO videos with UMI and robot teleoperation data to learn transferable manipulation skills across embodiments~\citep{nvidia2026gr00t2}.

However, visual observations alone cannot fully capture physical interactions: contact states and tactile forces are not directly observable, and fingers are frequently occluded during manipulation. Recent work has therefore explored synchronized visual-tactile learning. TouchScale provides 500 hours of human interaction data with aligned egocentric RGB-D video and dense bimanual full-hand tactile measurements, improving contact prediction and downstream manipulation~\citep{li2026touchscale}. EgoTac further demonstrates the potential of visual-tactile integration by predicting spatially resolved tactile states from egocentric video using millions of image-tactile pairs~\citep{zhang2026egotacinthewildtactileprediction}. These advances highlight the importance of tactile information for learning contact-rich robotic skills.

Instrumented gloves capture synchronized hand motion and full-hand tactile signals during human-object interactions, providing complementary kinematic and contact information that is difficult to recover from video alone~\citep{song2025opentouch,zhang2026glove2hand}. However, their appearance differs substantially from bare hands, degrading vision-based hand tracking, as demonstrated by AirGlove~\citep{cui2026airglove}. Thus, while instrumented gloves enrich EGO recordings with physical interaction information, they also compromise accurate visual hand reconstruction.

A promising way to mitigate this degradation is to exploit the non-visual signals already available in glove-based collection systems. In such systems, EMF data can provide finger poses through inverse kinematics, while spatially resolved tactile responses provide evidence of contact. We therefore investigate how much these observations can improve tracking on the corresponding gloved video.

To answer this question, we propose TachinPose-VET, a multimodal hand tracking model that combines stereo video features with wrist-local EMF observations and spatially resolved full-hand tactile signals. The model learns a common hand representation under independent optical motion capture (MoCap) supervision.  We curate a synchronized multimodal dataset comprising 161 manipulation sessions (132 for training and 29 for validation), with 144,626 stereo timestamps and 289,252 RGB images. Each recording pairs calibrated egocentric stereo video with wrist-local EMF raw observations, glove-device-reconstructed skeletons, and full-hand tactile signals from 783 taxels per hand; independent optical MoCap references are used for supervision. We evaluate four modality combinations using the same dataset split and training strategy. Relative to the visual baseline, the full system reduces PA-MPJPE, Rel-MPJPE, and Abs-MPJPE by 27.47\%, 14.04\%, and 4.63\%, respectively. EMF observations account for most of the overall joint-error reduction, and tactile sensing further reduces PA-MPJPE by 2.36\% with EMF present.

Our contributions are twofold.

\begin{itemize}
    \item \textbf{Multimodal hand pose reconstruction.}
    A unified camera-space hand reconstruction framework that integrates
    stereo vision, wrist-local EMF observations, and full-hand tactile
    signals under independent optical motion capture (MoCap) supervision.

    \item \textbf{Synchronized MoCap-annotated capture resource.}
    A synchronized multimodal capture resource comprising 161 manipulation sessions, 144,626 stereo timestamps, and 289,252 RGB images. Each recording pairs calibrated egocentric stereo video with wrist-local EMF raw observations, glove-device-reconstructed skeletons, and full-hand tactile signals from 783 taxels per hand, together with independent optical MoCap references for supervision. This dataset enables joint modeling and systematic evaluation of visual, kinematic, and tactile cues for camera-space hand reconstruction, supporting modality-combination studies, cross-modal fusion, tactile-conditioned pose estimation, and contact-rich manipulation analysis.

\end{itemize}

\section{Related Work}

\subsection{Egocentric Hand Tracking}

Monocular hand reconstruction has progressed from image-based mesh recovery toward temporally consistent egocentric motion estimation. While HaMeR established a robust transformer-based baseline~\citep{pavlakos2024hamer} and HaWoR extended this to world-space motion~\citep{zhang2025hawor}, EgoHand achieves strong performance in egocentric hand reconstruction, reporting a wrist-relative MPJPE of 13.24 mm on H2O, compared with 19.35 mm for HaMeR~\citep{chen2026egohand}. By contrast, Glove2Hand instead uses generative appearance restoration to translate sensing-glove videos into bare-hand videos while preserving interaction signals~\citep{zhang2026glove2hand}. However, it outputs synthesized appearance rather than metric 3D pose, and its benefits for hand tracking are realized indirectly through downstream models.

Multi-view approaches complement monocular reconstruction by addressing depth ambiguity and improving cross-view consistency.  \citet{he2020epipolar} introduce Epipolar Transformers to leverage epipolar constraints for cross-view feature aggregation, while UmeTrack demonstrates an end-to-end framework for world-space reconstruction from synchronized fisheye cameras~\citep{han2022umetrack}.

\subsection{Multimodal Hand Tracking}

Wearable hand tracking has explored sEMG-based pose estimation~\citep{salter2024emg2pose,xi2026egoemg}, acoustic and electrical impedance sensing~\citep{lee2024echowrist,kyu2024eitpose}, and gloves integrating kinematic and tactile measurements~\citep{bianchi2016multimodalsensingglove,guan2026tactus}. EgoEMG combines egocentric images with wrist sEMG under MoCap supervision~\citep{xi2026egoemg}. However, sEMG captures muscle activation rather than directly measuring hand kinematics or physical contact, and cross-user generalization remains challenging~\citep{salter2024emg2pose}. AVI-HT instead fuses egocentric images with glove-mounted 6-DoF IMUs, reducing mean keypoint error by 16.1\% and wrist-aligned error by 24.2\% over its evaluated baselines~\citep{kou2026aviht}.

Unlike AVI-HT, which fuses images with glove-mounted IMUs, TachinPose-VET combines stereo visual features with wrist-local EMF observations and spatially addressed full-hand tactile signals. EMF provides complementary local kinematic cues, while spatial tactile patterns indicate contact distribution and constrain plausible finger-object configurations.

\section{Method}
\label{sec:method}

Fig.~\ref{fig:architecture} illustrates the TachinPose-VET architecture and inference pipeline. For each hand, TachinPose-VET takes an eight-frame stereo clip (T8), camera calibration, and synchronized glove observations.
It predicts a SOMA-Hand mesh and 21 landmarks in the physical reference-camera frame.
The stereo encoder first extracts visual features, while the EMF and tactile branches independently encode glove observations into sensor tokens. These tokens sequentially condition the visual features through cross-attention. The resulting multimodal features are then aggregated across eight frames for final hand reconstruction. Optical landmarks supervise the output during training; inference uses the recorded images and sensors.

\subsection{Geometry-aware Stereo Encoding}

Fisheye images are remapped to hand-centered virtual pinhole crops, retaining crop rotations and intrinsics.
A shared frozen DINOv3 backbone encodes both views~\citep{simeoni2025dinov3}.
Calibration maps patch rays from both views into a common camera frame, allowing reference-view features to attend to auxiliary-view features with a soft epipolar compatibility bias.
Specifically, the cross-view attention logits are augmented by a soft bias that measures ray compatibility under the calibrated geometry; this favors geometrically consistent image evidence while retaining content-based attention.
Unavailable views and invalid patches are masked.
This follows the established use of epipolar geometry as a fusion prior~\citep{he2020epipolar} (Appendix~\ref{app:geometry}).
The resulting geometry-aware stereo features serve as the initial visual representation and are passed to the subsequent sensor conditioning stages.

\subsection{EMF Conditioning}

The EMF branch encodes five six-degree-of-freedom sensor observations (\textbf{EMF raw}) and 21 landmarks reconstructed by the device solver (\textbf{EMF Skeleton}).
Both use metric anatomical wrist-local coordinates.
Separate projections and anatomical slot embeddings encode local kinematics.
The two streams are jointly enabled or removed in the modality ablation.
The resulting EMF-Raw and EMF Skeleton tokens are sequentially integrated into the visual features, providing complementary wrist-local kinematic information for hand pose reconstruction.

\begin{figure*}[!tbp]
 \centering
 \rssincludegraphics[.78\textwidth]{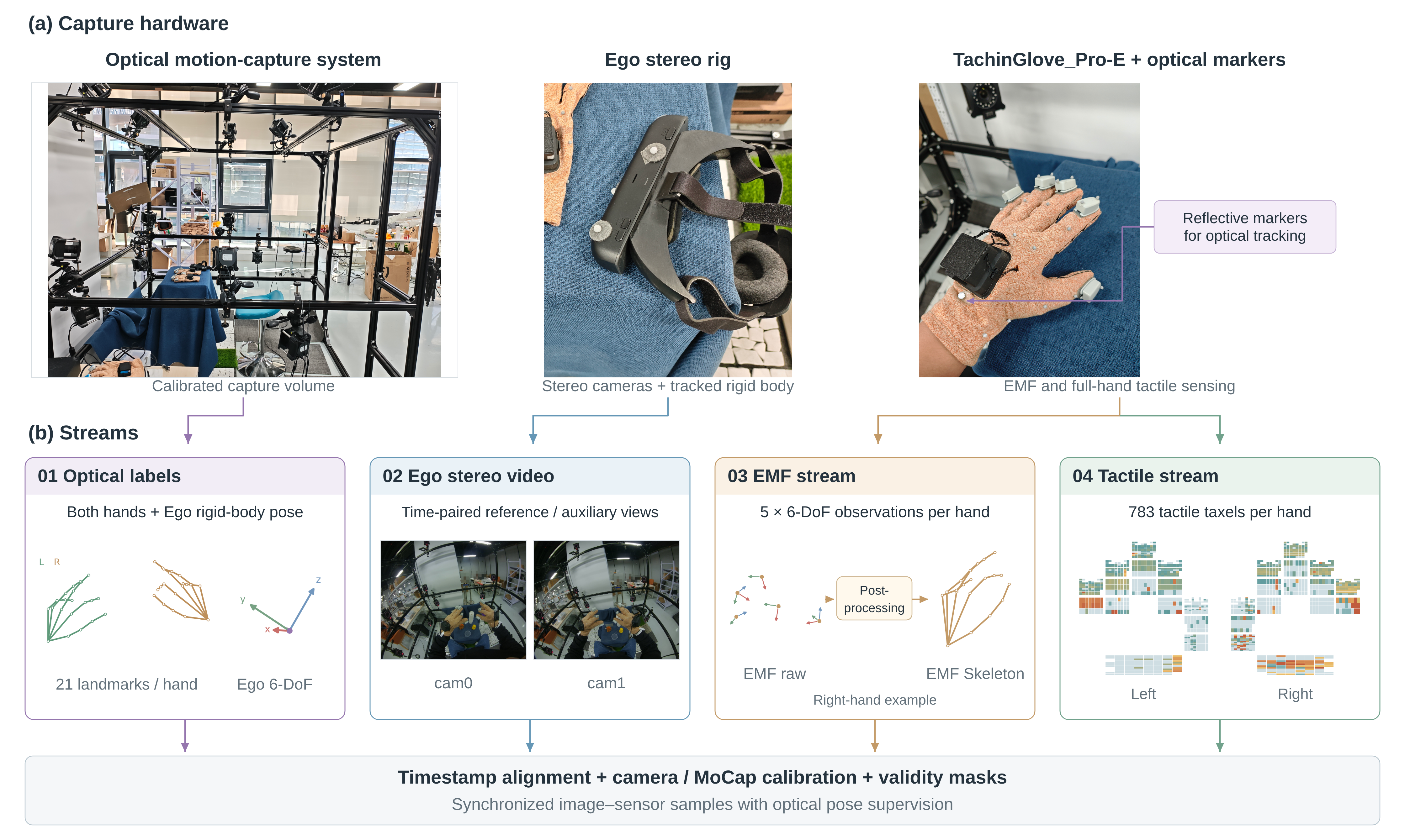}
 \caption{Synchronized multimodal data collection. (a) Optical motion-capture setup, egocentric stereo rig, and TachinGlove\_Pro-E gloves with optical markers. (b) Optical labels, stereo video, EMF, and bilateral tactile signals are synchronized and calibrated to form multimodal samples.}
 \label{fig:data}
\end{figure*}

\subsection{Tactile Conditioning}

For each hand, the tactile branch takes normalized signals from all 783 tactile sensing elements (taxels) on the fingers and palm.
A frozen LingBot-Touch Small encoder~\citep{han2026lingbottouch} encodes the tactile sequence. Its piezoresistive pretraining data include recordings from the same glove model.
A trainable attention readout pools the encoder outputs into tactile tokens for each frame. Before pooling, it tags each encoded response with its finger or palm identity, index in the encoder layout, measured 3D location, and time within the clip.
These tags distinguish similar responses from different hand regions before visual fusion (Appendix~\ref{app:sensors}).

\subsection{Sensor-to-Visual Fusion}

Starting from stereo features, visual queries receive sequential residual updates from EMF raw, EMF Skeleton, and tactile tokens:
\[
 F_t^{(m+1)}=F_t^{(m)}+
 \operatorname{CrossAttn}_m(F_t^{(m)},Z_t^m;M_t^m).
\]
Here, $t$ indexes the frame within the eight-frame clip, and
$m\in\{0,1,2\}$ indexes the three conditioning stages.
$F_t^{(m)}$ denotes the visual features before the $m$-th update,
$Z_t^m$ denotes the corresponding modality-specific tokens, and
$M_t^m$ denotes their validity mask.
$\operatorname{CrossAttn}_m$ represents cross-attention using visual
features as queries and sensor tokens as keys and values.
The residual connection preserves the existing visual features while
incorporating sensor information.

Validity masks distinguish missing observations from valid zero signals.
The common reconstruction objective trains these conditioning interfaces to relate heterogeneous observations to the optical hand representation.

\begin{figure*}[!tbp]
 \centering
 \rssincludegraphics[.82\textwidth]{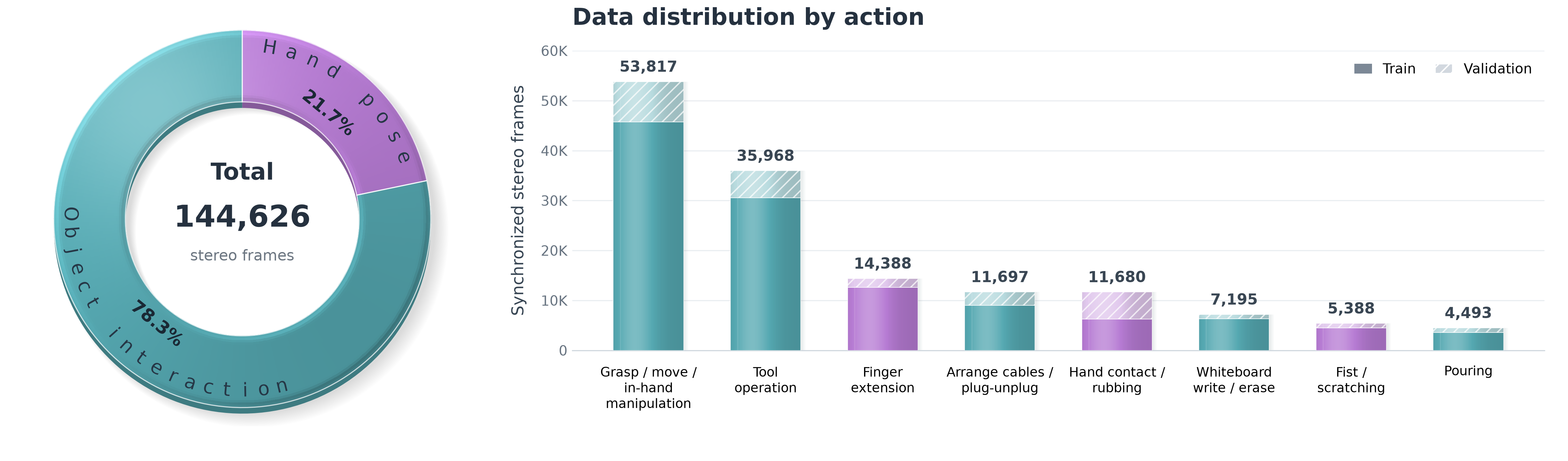}
 \caption{Activity composition of the 161-session dataset. The ring chart summarizes broad activity groups, while the bars show training and validation timestamps across eight session-level categories. Each session is assigned its dominant activity.}
 \label{fig:activity}
\end{figure*}

\subsection{Temporal Reconstruction and Supervision}

This stage receives the multimodally conditioned features from all
eight frames, integrating the visual, kinematic, and tactile
information accumulated by the preceding modules.

Pose-conditioned memory aggregates the short visual/sensor history before the EgoHand-initialized decoder predicts pose, shape, and camera parameters.
SOMA-Hand generates hand geometry~\citep{saito2026soma}; predicted depth and an independent image-based 2D branch support translation recovery.
Camera/crop conditioning~\citep{li2022cliff}, hand-side restoration, and crop rotations return the geometry to the physical reference camera.

All eight frame outputs in the clip receive the shared training objective:
\[
 \mathcal L_{\rm clip}=\frac18\sum_{t=0}^{7}
 \left(\mathcal L_{\rm native}^{t}
 +10\mathcal L_{\rm abs21}^{t}+10\mathcal L_{\rm rel21}^{t}\right).
\]
Here, $t$ indexes the eight frames, and the factor $1/8$ averages
the loss across the clip.
$\mathcal L_{\rm native}^{t}$ denotes the native reconstruction
loss, including parameter, geometry, camera placement, and 2D
regression supervision.
$\mathcal L_{\rm abs21}^{t}$ and $\mathcal L_{\rm rel21}^{t}$
denote the absolute camera-space and wrist-relative landmark losses,
respectively.
Both landmark losses are weighted by 10.

The native reconstruction objective follows EgoHand~\citep{chen2026egohand} and supervises fitted SOMA-Hand parameters, geometry, and camera placement; its direct 2D branch uses residual log-likelihood estimation (RLE)~\citep{li2021rle}.
Direct absolute and wrist-relative terms compare predictions with raw optical landmarks.
The tactile encoder uses offline clip context, and MoCap defines the reconstruction target.

\begin{table*}[!tbp]
 \centering
 \footnotesize
 \setlength{\tabcolsep}{3.5pt}
 \renewcommand{\arraystretch}{1.0}
 \caption{3D hand tracking errors across modality configurations. Lower is better. Best in bold.}
 \label{tab:main}
 \begin{tabular}{@{}l c c c r r r r r r@{}}
 \toprule
 Config. & Stereo & EMF & Tactile
 & \shortstack{PA-MPJPE\\(mm)}
 & \shortstack{Rel-MPJPE\\(mm)}
 & \shortstack{Abs-MPJPE\\(mm)}
 & \shortstack{Fingertip\\error (mm)}
 & \shortstack{Wrist\\position (mm)}
 & \shortstack{Wrist angle\\($^\circ$)} \\
 \midrule
A00 & \checkmark & -- & -- & 3.3679 & 5.3151 & 10.2497 & 11.7079 & 9.3139 & 3.4900 \\
A10 & \checkmark & \checkmark & -- & 2.5017 & 4.6484 & 9.8714 & 10.7196 & 9.3140 & 3.2762 \\
A01 & \checkmark & -- & \checkmark & 3.3317 & 5.2724 & 10.2577 & 11.7083 & \textbf{9.3002} & 3.3630 \\
A11 & \checkmark & \checkmark & \checkmark & \textbf{2.4427} & \textbf{4.5688} & \textbf{9.7748} & \textbf{10.5675} & 9.3366 & \textbf{3.2327} \\
 \bottomrule
 \end{tabular}
\end{table*}

\section{Dataset}

\subsection{Data Collection}

Three collectors recorded 161 sessions in an optical motion-capture volume using an egocentric stereo rig and TachinGlove\_Pro-E gloves (Fig.~\ref{fig:data}).
Each glove records five six-degree-of-freedom EMF sensor observations and tactile signals from 783 taxels.
Reflective markers on the gloves and rig provide independent optical hand landmarks and rig poses for supervision.

Four synchronized streams contain stereo RGB video, EMF raw observations and their derived skeleton, bilateral tactile signals, and optical labels for both hands and the rig.
The optical measurements supply 21 hand landmarks in the reference-camera frame. Inference uses only video and glove sensors; optical labels provide supervision.
Sessions cover hand postures, inter-hand contact, object manipulation, pouring, cable handling, writing/wiping, and tool use; the session-level activity distribution is shown in Fig.~\ref{fig:activity}.

The dataset contains 161 sessions (132 training and 29 validation), comprising 144,626 synchronized stereo timestamps and 289,252 RGB images. Evaluation uses hand-specific T8 windows, with the final frame as the target, yielding 20,483 per-hand targets (13,336 left-hand and 7,147 right-hand) across 15,472 distinct source timestamps. Left and right hands at the same timestamp are counted as separate targets.

\subsection{Synchronization and Coordinate Conventions}

Recorded timestamps and session-specific offsets align the streams.
Glove lookup uses the latest observation at or before the image timestamp, masking stale or invalid values.
Optical labels are interpolated at the target time.
Stereo and camera-to-rig calibration relate the views, tracked rig, and reference camera; EMF remains wrist-local, while tactile signals use a fixed sensor-layout atlas.

Raw optical landmarks supervise and evaluate geometry; regularized SOMA-Hand fitting provides additional parameter labels.

\section{Experiments}

\subsection{Training Protocol and Metrics}

All four configurations start from identical DINOv3 pretrained parameters provided by EgoHand and are independently trained with seeds 17 and 42. Each run uses T8 clips, a global batch size of 128, and 13,540 updates over ten epochs.
They share training windows, the AdamW schedule, and objectives, with matched sample order across configurations within each seed.
DINOv3 and LingBot-Touch remain frozen.
Every configuration retains stereo and historical context. The visual baseline (A00) removes the EMF and tactile branches.

All reported model comparisons use the final checkpoint after the tenth training epoch (Last@10) for every configuration. Table~\ref{tab:main} reports the validation results averaged across seeds 17 and 42.
PA-MPJPE and wrist-relative Rel-MPJPE are the primary articulation metrics: PA removes a global similarity transform, whereas Rel subtracts the wrist but retains orientation and scale.
Camera-space Abs-MPJPE, absolute fingertip error, wrist position, and wrist angle assess localization.
Distances are in millimeters and angles in degrees; lower is better.
All models share fixed validation targets and precision settings.
Each validation target is the final frame of an independently reset T8 window.
Evaluation uses raw decoded predictions.
All configurations share target identities and validity rules. Appendices~\ref{app:skeleton}--\ref{app:acceleration} give the skeleton comparison and temporal diagnostics.

\subsection{Results and Discussion}

Table~\ref{tab:main} summarizes the quantitative comparison across modality configurations. On the same gloved recordings, the full model (A11) reduces PA-MPJPE from 3.3679 to 2.4427 mm (27.47\%), Rel-MPJPE from 5.3151 to 4.5688 mm (14.04\%), and Abs-MPJPE from 10.2497 to 9.7748 mm (4.63\%) relative to the stereo-only baseline (A00). The gains are strongest on articulation-related metrics: A11 achieves the lowest error on five of the six evaluation metrics, while A01 attains the lowest wrist-position error (9.3002 mm). Absolute fingertip error also decreases from 11.7079 to 10.5675 mm, while wrist-position error remains comparable (9.3139 vs. 9.3366 mm). Overall, multimodal sensing primarily improves hand articulation and fingertip reconstruction while maintaining comparable global wrist localization.

The ablation results demonstrate complementary contributions from EMF and tactile sensing. EMF provides the primary kinematic improvement, while full-hand tactile signals contribute additional gains beyond EMF alone, further reducing PA-MPJPE by 2.36\%. This demonstrates that spatially distributed contact information provides complementary cues to wrist-local kinematic observations, further improving hand articulation reconstruction. Together, the two sensing modalities provide richer information for reconstructing hand pose than either modality alone.

Despite these encouraging results, we acknowledge several limitations in the current experimental setup that warrant further investigation. First, our dataset does not include frame-level contact or visibility labels. Furthermore, the optical interpolation and SOMA-Hand fitting processes add uncertainty to the supervision and reference geometry. 

\section{Conclusion}
TachinPose-VET combines egocentric stereo video with wrist-local EMF observations and full-hand tactile signals to improve 3D hand reconstruction in multimodal demonstrations. On the same gloved images and with a ten-epoch budget, it reduces PA-MPJPE by 27.47\% and wrist-relative MPJPE by 14.04\% relative to the EgoHand-based visual baseline. EMF provides the primary kinematic improvement, while full-hand tactile signals deliver additional complementary gains, further improving articulation accuracy when combined with EMF.

Beyond tracking accuracy, TachinPose-VET provides an algorithmic and data foundation for future multimodal EGO data collection. The proposed reconstruction framework offers a means of recovering more reliable hand poses from instrumented-glove recordings, while the synchronized MoCap-annotated dataset provides multimodal training and evaluation resources for developing future hand tracking methods. Together, they support the collection and reconstruction of large-scale human manipulation demonstrations with synchronized hand motion and contact-related information, contributing to the development of multimodal datasets for embodied intelligence.

\clearpage
\balance
\interlinepenalty=10000

\bibliographystyle{plainnat}
\bibliography{references_blind}

\clearpage
\nobalance
\interlinepenalty=0
\appendices

\section{Geometry and Coordinate Frames}
\label{app:geometry}

\subsection{Camera Transforms and Landmark Topology}

Let \(T_{A\leftarrow B}\) map homogeneous coordinates from frame \(B\) to frame \(A\). The optical world \(W\), tracked stereo rig \(R\), and physical camera \(C_v\) are related by
\begin{equation}
 T_{W\leftarrow C_v}(t)=T_{W\leftarrow R}(t)T_{R\leftarrow C_v}.
\end{equation}
Optical ground truth is mapped to the physical reference camera \(C_0\) by \(T_{C_0\leftarrow W}(t)\). Each hand-centered virtual camera \(V_v\) has its own calibrated intrinsics and crop-to-source rotation. In the reference crop, a physical camera point becomes \(p^{V_0}=R_{C_0\leftarrow V_0}^{\top}p^{C_0}\). The network uses a canonical-left convention. For a right-hand crop, a horizontal reflection is applied consistently to the image, metadata, and crop-space geometry. Decoding inverts the hand-side reflection and applies the crop-to-source rotation to recover physical camera coordinates.

The zero-indexed selector from the native 25 SOMA-Hand landmarks to the 21 evaluation landmarks is
\[
 \begin{gathered}
 0,1,2,3,4,6,7,8,9,11,12,\\
 13,14,16,17,18,19,21,22,23,24.
 \end{gathered}
\]
The output order starts at the wrist, followed by thumb CMC, MCP, IP, and tip, then MCP, PIP, DIP, and tip for each long finger in index-to-little order. CMC and MCP denote carpometacarpal and metacarpophalangeal joints. IP, PIP, and DIP denote interphalangeal, proximal interphalangeal, and distal interphalangeal joints. The fingertip indices are \(\mathcal F=\{4,8,12,16,20\}\).

The anatomical wrist frame has origin \(p_0\), with \(z\) along the wrist-to-middle-MCP vector \(p_9-p_0\). Projecting \(p_1-p_0\) perpendicular to \(z\) gives \(x\) after normalization, and \(y=z\times x\). With \(R_{\mathrm{wrist}}=[x\;y\;z]\) computed independently for each skeleton, the wrist-angle error is
\begin{equation}
 \alpha=\frac{180}{\pi}\arccos\!\left[
 \operatorname{clip}\!\left(
 \frac{\operatorname{tr}(R_{\rm pred}^{\top}R_{\rm ref})-1}{2},
 -1,1\right)\right].
\end{equation}

\subsection{Stereo Attention and Epipolar Distance}

Let \(a_i\) and \(b_j\) be unit patch rays in common reference-camera axes and \(u\) the vector from the reference to the auxiliary camera center. For the plane spanned by \(u\) and \(a_i\), the normalized ray residual and the additive attention bias are
\begin{align}
 n_i&=\frac{u\times a_i}{\|u\times a_i\|},\qquad d_{ij}=|n_i^\top b_j|,\\
 B_{ij}&=\max\!\left(-80,-\frac{d_{ij}^2}{2\sigma^2}\right),
 \qquad \sigma=0.025.
\end{align}
Reference patches query the full auxiliary grid using
\begin{equation}
 F_t^{\rm stereo}=F_t^0+
 W_o\,\operatorname{softmax}\!\left(
 \frac{QK^\top}{\sqrt{d_h}}+B+M\right)V,
\end{equation}
where \(M\) masks invalid auxiliary patches. The projection width is 256 with eight heads, so \(d_h=32\). The residual is zero when the auxiliary view has no valid patches.

With \([u]_\times a_i=u\times a_i\), the residual is \(|b_j^\top[u]_\times a_i|/\|u\times a_i\|\), the sine of the unsigned angle between \(b_j\) and the plane. For the relative transform \(p_s=Rp_r+t\), the auxiliary ray in its own camera axes is \(c_j=Rb_j\) and \(u=-R^\top t\). The same residual is
\begin{equation}
 d_{ij}=\frac{|c_j^\top E a_i|}{\|Ea_i\|},\qquad
 E=[t]_\times R .
\end{equation}
Thus zero residual satisfies the usual epipolar constraint. When the baseline is negligible, the implementation uses \(\|a_i-b_j\|\). A query ray collinear with a nonzero baseline receives a neutral geometric bias.

\section{EMF Tokenization and Tactile Readout}
\label{app:sensors}

\subsection{EMF Interfaces}

EMF raw supplies a \(5\times9\) array with a metric position and the first two rotation-matrix columns for each of five six-degree-of-freedom sensor observations. EMF Skeleton supplies \(21\times3\) landmarks reconstructed by the device solver. Each uses wrist-local coordinates. Both hands are cached in canonical anatomical-right axes. To convert to canonical anatomical-left axes, the reflection \(D=\operatorname{diag}(1,-1,1)\) maps positions to \(Dp\) and rotations to \(DRD\). Each stream projects to width 1280 with a linear layer, GELU, and layer normalization, then adds its own learned anatomical slot embeddings. The two token streams condition visual queries in separate residual cross-attention steps.

\subsection{Tactile Normalization and Layout}

The five finger groups contain 258, 117, 117, 117, and 85 taxels, totaling 694, and the palm contains 89. For raw response \(x\) in sensor slot \(s\), let \(a_s,b_s\) be the first and 99th percentiles of the log-transformed training responses for that slot. The model uses a dimensionless response
\begin{equation}
 \tilde p=\operatorname{clip}\!\left(
 \frac{\log(1+\max(x,0))-a_s}{\max(b_s-a_s,10^{-6})},
 0,1\right).
\end{equation}
Each valid scalar is encoded as \([0,0,\tilde p]\), with positions supplied separately from a fixed, side-specific sensor atlas. Coverage masks distinguish physical taxels from storage padding. Observation masks distinguish missing measurements from valid zero responses.

\subsection{Frozen Encoding and Frame-conditioned Readout}

The finger and palm routes share a frozen LingBot-Touch Small encoder~\citep{han2026lingbottouch}. For each eight-frame clip, the input shapes are \(8\times5\times258\times3\) for fingers and \(8\times5\times89\times3\) for the palm, excluding the batch dimension. The palm occupies one valid storage slot and has its own downstream part identity. Two four-frame tubelets yield \(1388\) finger and \(178\) palm tokens, totaling \(1566\) tokens of width \(1536\) before masking. A taxel's tubelet token is valid when all four observations are valid.

The two outputs are concatenated as \(H\). The readout uses trainable key/value projections with part, slot, fixed 3D position, and relative tubelet-time embeddings \(A\). Sixteen learned queries are conditioned on the target frame's normalized index and clip-relative timestamp. The resulting per-frame tokens are
\begin{equation}
 Z_t^{\rm tactile}=\operatorname{Readout}(Q+g(t),H,A)
 \in\mathbb R^{16\times1280}.
\end{equation}
The readout and residual fusion are trained with the reconstruction objective. Finger and palm tokens share the readout context.

\section{Device and Optical Skeleton Conventions}
\label{app:skeleton}

EMF Skeleton is the glove solver's wrist-local reconstruction. The optical reference is a separately recorded 21-landmark skeleton. The two representations share anatomical correspondences while using their own joint centers, segment lengths, and configuration conventions.

\begin{figure}[!t]
 \centering
 \rssincludegraphics[\columnwidth]{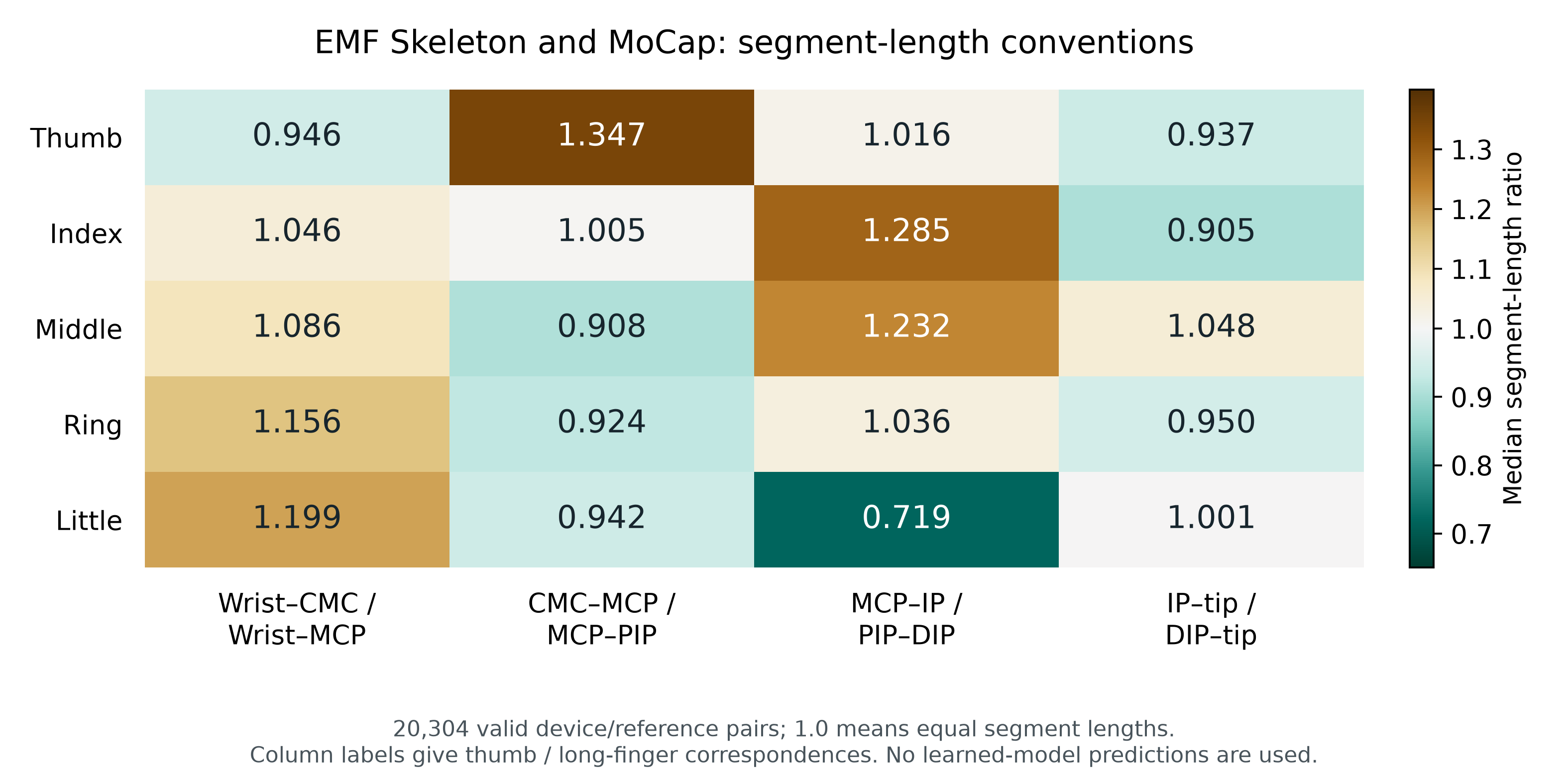}
 \caption{Median EMF Skeleton to optical-reference segment-length ratios on the 20,304 shared targets. A ratio of one indicates equal segment lengths.}
 \label{fig:appendix-bones}
\end{figure}

On the 20,304 common synchronized targets, the mean absolute relative segment-length difference is 10.82\%. Fig.~\ref{fig:appendix-bones} shows the median device-to-optical ratio for all 20 segments. PA-MPJPE of the direct device skeleton against the optical reference is 9.8148\,mm. Replacing both skeletons' segment lengths with the same training-set medians changes this value to 9.2297\,mm. The remaining discrepancy includes differences in joint-center conventions and reconstructed configurations. These values describe agreement between the two representations.

Using the 15 geometric bend angles defined in Appendix~\ref{app:motion}, the mean static angle difference between the device skeleton and MoCap is \(11.4811^\circ\), and the five finger-base mean is \(10.3804^\circ\). The multimodal model uses the device skeleton as an input while learning to reconstruct the optical target convention.

\section{Local Motion Increments}
\label{app:motion}

\begin{figure*}[!t]
 \centering
 \rssincludegraphics[.82\textwidth]{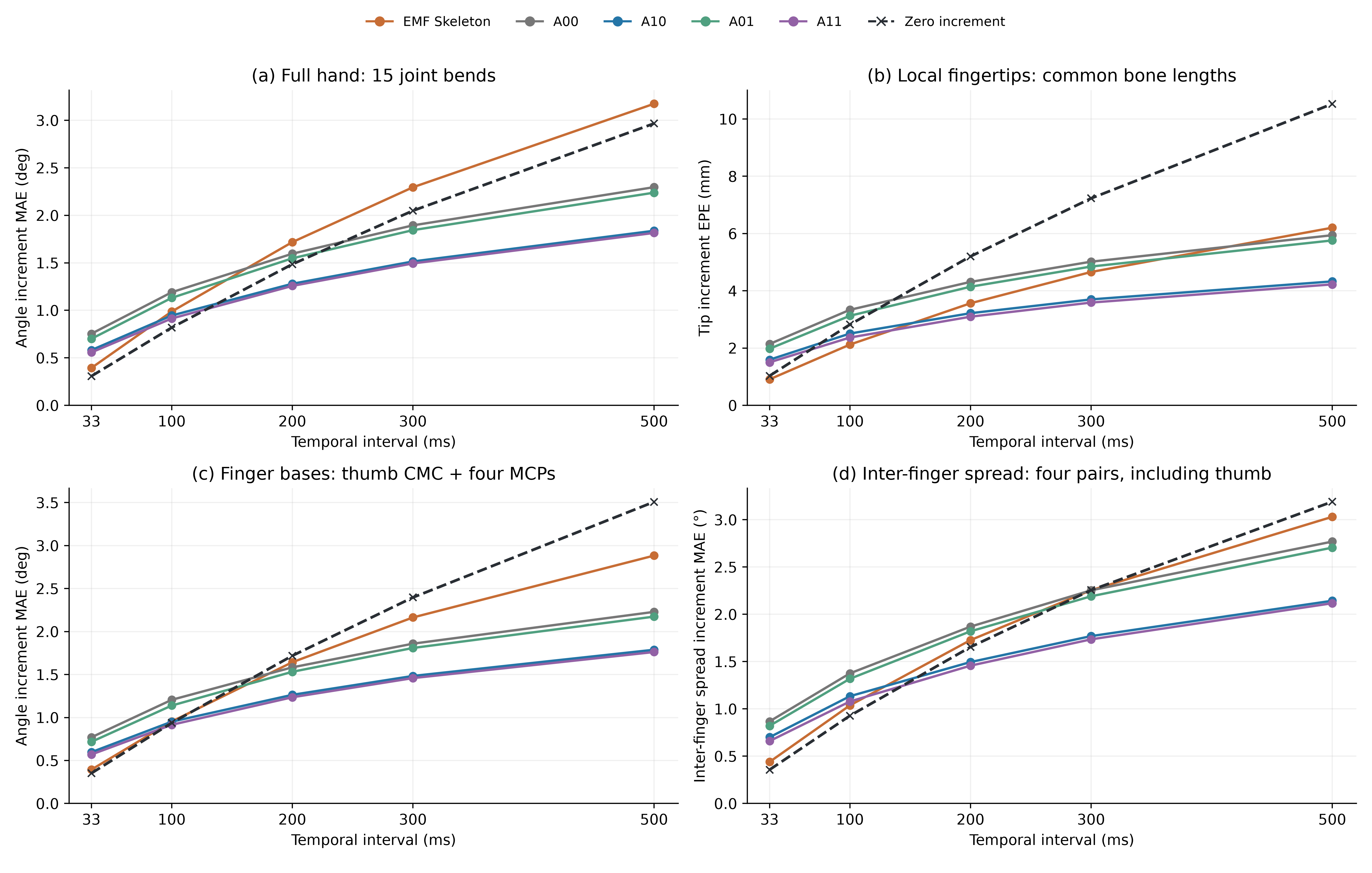}
 \caption{Absolute local-motion increment errors on seed 17 Last@10 predictions. The panels show (a) 15 joint bends, (b) local fingertips with common segment lengths, (c) five finger-base bends, and (d) four adjacent-finger spread angles including thumb--index. The dashed line is the zero-increment reference.}
 \label{fig:appendix-motion}
\end{figure*}

\begin{table*}[!t]
 \centering\small
 \setlength{\tabcolsep}{4pt}
 \caption{Seed 17 Last@10 local-motion increment errors at each nominal interval. EMF denotes the direct device skeleton and Zero denotes the zero-increment reference. Each row uses the shared temporal pairs described in Appendix~\ref{app:motion}.}
 \label{tab:appendix-motion-values}
 \begin{minipage}[t]{.48\textwidth}
  \centering
  (a) 15 joint-bend MAE (\({}^\circ\))\par\smallskip
  \begin{tabular}{@{}rrrrrrr@{}}
   \toprule
   ms & EMF & A00 & A10 & A01 & A11 & Zero \\
   \midrule
   33 & 0.3931 & 0.7533 & 0.5811 & 0.7000 & 0.5569 & 0.3068 \\
   100 & 0.9875 & 1.1905 & 0.9455 & 1.1313 & 0.9141 & 0.8185 \\
   200 & 1.7180 & 1.5960 & 1.2797 & 1.5476 & 1.2571 & 1.4853 \\
   300 & 2.2955 & 1.8945 & 1.5144 & 1.8441 & 1.4937 & 2.0488 \\
   500 & 3.1745 & 2.2965 & 1.8375 & 2.2386 & 1.8148 & 2.9669 \\
   \bottomrule
  \end{tabular}
 \end{minipage}%
 \hfill
 \begin{minipage}[t]{.48\textwidth}
  \centering
  (b) Local fingertip EPE (mm)\par\smallskip
  \begin{tabular}{@{}rrrrrrr@{}}
   \toprule
   ms & EMF & A00 & A10 & A01 & A11 & Zero \\
   \midrule
   33 & 0.9078 & 2.1423 & 1.5925 & 1.9770 & 1.5015 & 1.0298 \\
   100 & 2.1224 & 3.3360 & 2.5073 & 3.1283 & 2.3681 & 2.8216 \\
   200 & 3.5651 & 4.3115 & 3.2181 & 4.1425 & 3.0958 & 5.2017 \\
   300 & 4.6578 & 5.0176 & 3.6995 & 4.8476 & 3.5895 & 7.2297 \\
   500 & 6.2039 & 5.9418 & 4.3281 & 5.7598 & 4.2242 & 10.5278 \\
   \bottomrule
  \end{tabular}
 \end{minipage}
 \par\medskip
 \begin{minipage}[t]{.48\textwidth}
  \centering
  (c) Five finger-base MAE (\({}^\circ\))\par\smallskip
  \begin{tabular}{@{}rrrrrrr@{}}
   \toprule
   ms & EMF & A00 & A10 & A01 & A11 & Zero \\
   \midrule
   33 & 0.3934 & 0.7695 & 0.5966 & 0.7167 & 0.5694 & 0.3513 \\
   100 & 0.9536 & 1.2058 & 0.9514 & 1.1392 & 0.9153 & 0.9375 \\
   200 & 1.6431 & 1.5835 & 1.2637 & 1.5318 & 1.2354 & 1.7185 \\
   300 & 2.1637 & 1.8587 & 1.4833 & 1.8089 & 1.4583 & 2.3965 \\
   500 & 2.8833 & 2.2287 & 1.7882 & 2.1736 & 1.7617 & 3.5083 \\
   \bottomrule
  \end{tabular}
 \end{minipage}%
 \hfill
 \begin{minipage}[t]{.48\textwidth}
  \centering
  (d) Inter-finger spread MAE (\({}^\circ\))\par\smallskip
  \begin{tabular}{@{}rrrrrrr@{}}
   \toprule
   ms & EMF & A00 & A10 & A01 & A11 & Zero \\
   \midrule
   33 & 0.4392 & 0.8677 & 0.7004 & 0.8208 & 0.6597 & 0.3565 \\
   100 & 1.0374 & 1.3758 & 1.1342 & 1.3187 & 1.0785 & 0.9280 \\
   200 & 1.7276 & 1.8701 & 1.4953 & 1.8204 & 1.4573 & 1.6545 \\
   300 & 2.2551 & 2.2537 & 1.7697 & 2.1909 & 1.7355 & 2.2556 \\
   500 & 3.0309 & 2.7689 & 2.1434 & 2.7052 & 2.1171 & 3.1907 \\
   \bottomrule
  \end{tabular}
 \end{minipage}
\end{table*}

\subsection{Metrics}

For a landmark triplet \((a,b,c)\), let \(u=p_b-p_a\) and \(v=p_c-p_b\). The geometric bend is
\begin{equation}
 \theta_b=\frac{180}{\pi}\operatorname{atan2}(\|u\times v\|,u^\top v).
\end{equation}
A straight configuration has zero bend. The 15 bends cover thumb CMC, MCP, and IP and each long finger's MCP, PIP, and DIP. The five finger-base angles use the wrist-to-base direction as the proximal ray. For lag \(k\), the bend metric averages \(|\Delta_k\hat\theta(t)-\Delta_k\theta(t)|\) over all 15 bends, and the finger-base metric averages over the five bases. Here \(\Delta_k\theta(t)=\theta(t+k)-\theta(t)\).

For local fingertips, each skeleton is expressed in its own anatomical wrist frame at each endpoint. We keep parent-to-child directions and apply common segment lengths,
\begin{equation}
 q_0=0,\qquad q_j=q_{\pi(j)}+
 \ell_j\frac{p_j-p_{\pi(j)}}{\|p_j-p_{\pi(j)}\|},
 \label{eq:appendix-common-bones}
\end{equation}
where \(\pi(j)\) is the parent and \(\ell_j\) is the corresponding median from valid optical frames in the 132 training sessions. The local fingertip endpoint error is the mean Euclidean distance between the predicted and reference increments \(\Delta_k q_f(t)\) over the five tips, reported in millimeters.

Inter-finger spread is a planar geometric measure. For each skeleton, the palm normal \(n\) is the normalized cross product of wrist-to-index-MCP and wrist-to-little-MCP. We project the thumb MCP-to-IP direction and all long-finger MCP-to-PIP directions onto that plane. Let \(d_a,d_b\) be normalized projected directions. The signed angle between them is
\begin{equation}
 \phi_{ab}=\frac{180}{\pi}\operatorname{atan2}
 \!\left(n^\top(d_a\times d_b),d_a^\top d_b\right).
\end{equation}
The four pairs are thumb--index, index--middle, middle--ring, and ring--little. Angle increments and their residuals are wrapped to \([-180^\circ,180^\circ)\). Projections shorter than 10\% of the original segment are invalid. The metric averages the absolute wrapped error across the four equally weighted pairs.

\subsection{Evaluation Support and Results}

For the motion and acceleration diagnostics, the four learned methods use seed 17 Last@10 checkpoints (epoch 10, step 13,540). Each target is the final output of an independent T8 window, with no additional filtering. Of 20,483 validation targets, 20,409 have valid predictions for every model and 20,304 also have valid EMF Skeleton observations.

The temporal pairs belong to the same session and physical hand, at original source-frame lags \(k\in\{1,3,6,9,15\}\). Elapsed time must lie within \([0.5,1.5]\,k/30\) seconds. Each method and the zero-increment reference share the same valid pairs for a given metric and interval. The spread metric additionally requires valid projections for all four angles at both endpoints. We average per-pair scores equally. At 33, 100, 200, 300, and 500\,ms respectively, the first three metrics use 19,712, 18,682, 17,365, 16,380, and 15,570 pairs. Spread uses 19,543, 18,499, 17,165, 16,167, and 15,330 pairs.

Fig.~\ref{fig:appendix-motion} and Table~\ref{tab:appendix-motion-values} report all five intervals. At 200, 300, and 500\,ms, A11 has lower mean errors than direct EMF Skeleton on all four metrics. At 500\,ms, the 15-angle error is \(1.8148^\circ\) for A11 and \(3.1745^\circ\) for EMF Skeleton, and fingertip error is 4.2242\,mm and 6.2039\,mm, respectively. At 33\,ms, the device skeleton has lower mean error on both of these metrics. The zero-increment reference scores a prediction of zero change, quantifying reference motion on the same set of pairs.

\clearpage
\raggedbottom
\balance
\section{Acceleration Diagnostics}
\label{app:acceleration}

The world-frame wrist-relative diagnostic follows EgoHand~\citep{chen2026egohand}. The external camera-to-world transform is applied to predicted and optical landmarks, then each skeleton's own wrist position is subtracted. For the resulting points \(X_{t,j}\), define a second difference \(D^2X_{t,j}=X_{t+1,j}-2X_{t,j}+X_{t-1,j}\). The error at the center of a valid triple is
\begin{equation}
 e_{\rm accel}(t)=\frac{1}{21}\sum_{j=0}^{20}
 \|D^2\hat X_{t,j}-D^2X_{t,j}\|_2 .
\end{equation}
The wrist contributes zero. Triples consist of consecutive original frames of the same session and hand, with all three observations valid. Reported units are mm/frame\({}^2\) without dividing by measured time. The 90th percentile (p90) is computed over the per-triple errors after the joint average. The zero-acceleration reference sets the predicted second difference to zero.

The world-frame analysis covers 19,249 common triples from 29 sessions, with a median adjacent-frame interval of 33.334\,ms. EMF Skeleton has no independent world-frame wrist pose. To compare against it, the local diagnostic applies the same second difference to the anatomical wrist-frame points with common lengths from Eq.~\eqref{eq:appendix-common-bones}, using 19,158 common triples.

\begin{table}[!ht]
 \centering\small
 \setlength{\tabcolsep}{4pt}
 \caption{Acceleration error (mm/frame\({}^2\)) for seed 17 Last@10. Bold compares methods that produce a skeleton within each coordinate setting.}
 \label{tab:appendix-acceleration}
 \begin{tabular}{lrrrr}
  \toprule
  & \multicolumn{2}{c}{World wrist-relative} & \multicolumn{2}{c}{Local common-bone} \\
  \cmidrule(lr){2-3}\cmidrule(lr){4-5}
  Method & Mean & p90 & Mean & p90 \\
  \midrule
  A00 & 2.3800 & 3.9691 & 1.7097 & 2.7851 \\
  A10 & 2.0467 & 3.4890 & 1.3024 & 2.1046 \\
  A01 & 2.2083 & 3.7028 & 1.5746 & 2.5861 \\
  A11 & \textbf{1.9327} & \textbf{3.2767} & 1.2386 & 2.0137 \\
  EMF Skeleton & -- & -- & \textbf{0.5644} & \textbf{1.3723} \\
  Zero acceleration & 0.8351 & 1.9712 & 0.4512 & 1.0586 \\
  \bottomrule
 \end{tabular}
\end{table}

As Table~\ref{tab:appendix-acceleration} shows, A11 reduces mean world-frame error by 18.79\% relative to A00. On the local diagnostic, the device skeleton scores lower than all learned models, and the zero-acceleration reference scores lowest in both settings. These scores measure agreement in second differences and are sensitive to reference motion magnitude. Pose accuracy is reported separately in Table~\ref{tab:main}.

\end{document}